\documentclass[conference]{IEEEtran}
\usepackage{times}

\usepackage[numbers]{natbib}
\usepackage{multicol}
\usepackage[bookmarks=true]{hyperref}

\usepackage{amsmath,amssymb}
\usepackage{booktabs}
\usepackage{array}
\usepackage{graphicx}
\usepackage{xcolor}
\usepackage{colortbl}
\usepackage{pifont}
\usepackage{tikz}
\usepackage{capt-of}
\usepackage{tabularx}
\usepackage{algorithm}
\usepackage[noend]{algpseudocode}
\definecolor{mkblue}{HTML}{3B87D6}
\definecolor{mkred}{HTML}{D6453D}
\definecolor{oursband}{HTML}{E3F0FA}
\definecolor{grpAbg}{HTML}{E3EEFA}\definecolor{grpAfg}{HTML}{2B5C9E}
\definecolor{grpBbg}{HTML}{E4F3EB}\definecolor{grpBfg}{HTML}{2A7553}
\definecolor{grpCbg}{HTML}{FBEEDC}\definecolor{grpCfg}{HTML}{A35E14}
\newcommand{\mkyes}{\textcolor{mkblue}{\ding{51}}}
\newcommand{\mkpart}{\textcolor{mkblue}{(\ding{51})}}
\newcommand{\mkno}{\textcolor{mkred}{\ding{55}}}
\hypersetup{pdftitle={Between Contacts: Forecasting Demonstration Needs in Robot Imitation Learning},pdfauthor={Jiaqian Zhu, Yang Zhang}}
\hypersetup{colorlinks=true,citecolor=mkblue!80!black,linkcolor=mkblue!80!black,urlcolor=mkblue!80!black}

\makeatletter
\g@addto@macro\normalsize{\setlength\abovedisplayskip{2pt plus 1pt}\setlength\belowdisplayskip{2pt plus 1pt}\setlength\abovedisplayshortskip{0pt plus 1pt}\setlength\belowdisplayshortskip{1pt plus 1pt}}
\makeatother

\begin{document}

% paper title
\title{Between Contacts: Forecasting Demonstration\\ Needs in Robot Imitation Learning}

\author{\IEEEauthorblockN{Jiaqian Zhu\textsuperscript{1,*}\quad Yang Zhang\textsuperscript{2,\dag}}
\IEEEauthorblockA{\textsuperscript{1}Independent Researcher\quad \textsuperscript{2}University of North Texas\\
\texttt{jiaqianzhu915@gmail.com}\quad \texttt{Yang.Zhang@unt.edu}\\
\textsuperscript{*}Project leader\quad \textsuperscript{\dag}Corresponding author}}

\makeatletter
\let\@oldmaketitle\@maketitle
\renewcommand{\@maketitle}{\@oldmaketitle
  \begin{center}
  \includegraphics[width=\textwidth]{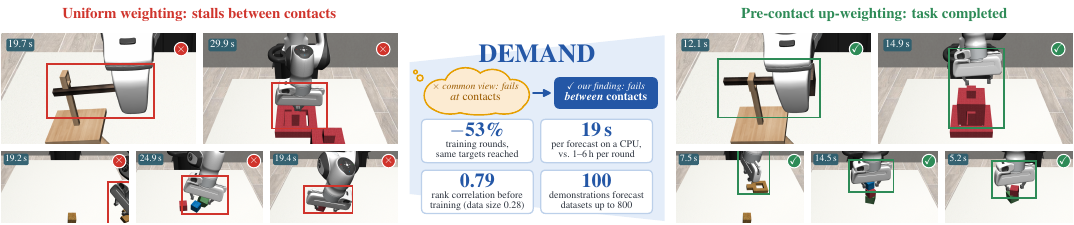}\par\vspace{-0.55em}
  \setcounter{figure}{0}\captionof{figure}{\textbf{Most failed imitation rollouts end between contacts, and DEMAND plans data for these segments before training.} Each pair of frames shows 2 BC-RNN policies trained on the same 200 demonstrations and started from the same initial state. Under uniform weighting (left), the policy times out in the free-space segment before a contact event. Up-weighting the frames that precede contact events (right) completes the task.}
  \label{fig:teaser}
  \end{center}\vspace{-1.1em}}
\makeatother
\maketitle

% DEMAND body, v9 structure (introduction, related work, method, experiments, conclusion), 2026-11-30.
\begin{abstract}
Demonstrations are a major recurring cost of imitation learning, and the data a new manipulation skill needs is still found by repeated rounds of collection, training and evaluation. We ask whether demonstration coverage near contacts, rather than the number of demonstrations, can forecast the capability of a policy on a new task and set its first collection budget before training. At the largest data sizes we tested, 74--95\% of failed rollouts ended between contacts across 3 imitation learners and 5 vision-language-action models in simulation, and the pattern persists under 4 perturbations. With timeouts counted separately, 83\% of BC-RNN failures at 800 demonstrations still end between contacts, and a rollout that enters a free-space segment fails there 4.6 times as often as one that enters a contact. We conjecture that contact constraints attenuate deviations, whereas between contacts only the policy corrects them, and it does so reliably where demonstrations are dense. Building on this conjecture, we propose \textbf{DEMAND} (\textbf{DEM}onstration \textbf{A}ssessment from lear\textbf{N}er \textbf{D}ensity), a framework that segments a task at contact events, measures the nearest-neighbor coverage of demonstrations at the onset of each event and converts it into a success forecast through an empirical familiarity law. The forecast yields a data plan for a target: the amount of data it requires, with emphasis on the frames that precede contacts. Removing the frames that precede contacts lowered success more than removing the contact frames (28.7\% against 36.2\%). Forecasts made before training ranked capability better than data size (Spearman 0.84 against 0.35 on held-out families and 0.79 against 0.28 on new families). With 200 demonstrations, up-weighting the frames that precede contacts reached 41.1\% success, against 34.3\% for up-weighting the contacts. In BC-RNN simulation, starting at the forecast budget reached the same targets as doubling from 25 demonstrations, with 53 to 54\% fewer training rounds and a similar number of demonstrations. DEMAND thus has the potential to replace trial and error with a data plan made before training.
\end{abstract}

\IEEEpeerreviewmaketitle

\section{Introduction}
\label{sec:intro}

Imitation learning turns demonstrations into robot skills, yet the collection of these demonstrations is a major recurring cost. Pretrained vision-language-action models reduce this cost without removing it, since each new task still requires its own fine-tuning data. A new skill therefore requires repeated rounds of collection, training and evaluation, each costing operator time and compute. This paper asks whether demonstration coverage near contacts, rather than the number of demonstrations, can forecast the capability of a policy on a new task and set its first collection budget before training. Answering it raises four questions. (Q1)~\textit{How does data relate to capability?} (Q2)~\textit{Where in the task is data missing?} (Q3)~\textit{How much data does a target require?} (Q4)~\textit{How should the gap be filled?}

Existing work addresses these questions only in part. Grasping, insertion and placement are widely regarded as the hardest phases, so data, sensing and control are often concentrated at contacts~\cite{liu2025factr,hou2025acp,hausdorfer2026where}. This view implicitly answers Q2. Curation methods and scaling laws address the others, but they require trained policies~\cite{agia2025cupid,chen2025demoscore,lin2025scaling}, and training-free scores rank demonstrations by quality rather than quantify how many a target requires~\cite{hejna2025deminf}.

Our analysis shows that most failed rollouts of imitation policies terminate between contacts, not at them (Fig.~\ref{fig:teaser}). The policy stalls or drifts in the free-space segment before the next contact, where deviations can accumulate outside the support of the demonstrations~\cite{ross2011dagger,simchowitz2025pitfalls}. We hypothesize that demonstration coverage near contact onsets, rather than the number of demonstrations, predicts whether these segments are traversed, and we test whether this signal generalizes across task families and can set initial data budgets.

Building on this hypothesis, we present DEMAND, a framework that links data to capability before any policy is trained (Sec.~\ref{sec:method}). DEMAND segments a task at contact events and measures the nearest-neighbor coverage of demonstrations at the onset of each event. An empirical familiarity law combines this coverage into a forecast of the success attained with a given amount of data. Inverted, the law addresses all four questions. DEMAND modifies neither the learner nor the hardware. This paper makes three contributions.
\begin{enumerate}
\item \textbf{Failure localization.} Across 784 policies and 403{,}500 rollouts with 3 imitation learners and 5 vision-language-action models, failed rollouts terminate mostly between contacts, and the frames of free-space segments matter more than those at contacts (Sec.~\ref{sec:exp}).
\item \textbf{Familiarity law.} An empirical law, built on contact events and nearest-neighbor coverage, whose forecasts are made before training and rank capability on task families not used to fit the law (Sec.~\ref{sec:method}).
\item \textbf{Data collection planning.} A procedure derived from the law that forecasts the data a target requires and emphasizes the frames that precede contacts. Replayed on existing BC-RNN training grids, it reaches the same targets as doubling the dataset with less than half the training rounds (Sec.~\ref{sec:plan}).
\end{enumerate}

\section{Related Work}
\label{sec:related}

\noindent\textbf{Data quality and curation.}\hspace{0.5em}
A growing body of work studies the quality of robot demonstrations. Quality measures such as action divergence, transition diversity~\cite{belkhale2023quality} and consistency~\cite{sakr2024consistency,zhu2024sampling} characterize a dataset but do not predict the success it attains. Curation methods typically require a trained policy or its rollouts. CUPID estimates the influence of each demonstration on the expected return~\cite{agia2025cupid}. DataMIL selects data with datamodels~\cite{dass2026datamil}. Demo-SCORE filters demonstrations with a classifier trained on policy rollouts~\cite{chen2025demoscore}, and SCRIM reweights states by their criticality to the task outcome~\cite{ciftci2026scrim}. Active collection directs new demonstrations toward the failures of a trained policy~\cite{dass2026guild,ankile2026mulligan,khanal2026diseil}. Most closely related, DemInf requires no trained policy and scores demonstrations with nearest-neighbor estimators of mutual information~\cite{hejna2025deminf}. Its scores rank demonstrations by quality but neither localize the deficiency within a task nor quantify the data a target requires. In contrast, DEMAND locates the missing data between contacts and forecasts the data a target requires (Table~\ref{tab:related}).

\noindent\textbf{Failures in contact-rich manipulation.}\hspace{0.5em}
Contact is commonly regarded as the principal difficulty of manipulation, so prior work concentrates on the contact phase, through force sensing and feedback~\cite{liu2025factr,oh2026factr2}, learned compliance~\cite{hou2025acp}, autonomous data collection in contact-rich regions~\cite{hausdorfer2026where} and hybrid force-position control~\cite{fang2026forcepolicy}. Failure analyses of vision-language-action models likewise examine contact-rich tasks~\cite{paresmorlans2026fact} and identify unstable execution as the largest source of errors~\cite{yu2026so101}. These studies improve or diagnose contact behavior, but none characterizes how failures shift across a task as the amount of data grows.

\begin{table}[t]
\centering\footnotesize
\setlength{\tabcolsep}{2.4pt}
\renewcommand{\arraystretch}{1.05}
\caption{Comparison of DEMAND with related methods}
\vspace{-0.7em}
\label{tab:related}
\resizebox{\columnwidth}{!}{%
\begin{tabular}{@{}l c ccccc@{}}
\toprule
 & & \multicolumn{2}{c}{\textbf{Failure analysis}} & \multicolumn{2}{c}{\textbf{Data requirement}} & \\
\cmidrule(lr){3-4}\cmidrule(lr){5-6}
\textbf{Method} & \textbf{Category} & \textbf{Bottleneck} & \textbf{Phases} & \textbf{Quantity} & \textbf{Allocation} & \textbf{Training-free} \\
\midrule
Scaling laws~\cite{lin2025scaling} & Scaling & \mkno & \mkno & \mkyes & \mkpart & \mkno \\
FSC~\cite{zha2025fsc} & Scaling & \mkno & \mkno & \mkyes & \mkyes & \mkno \\
Co-training~\cite{lin2026cotraining} & Scaling & \mkno & \mkno & \mkpart & \mkpart & \mkno \\
DemInf~\cite{hejna2025deminf} & Curation & \mkno & \mkno & \mkno & \mkpart & \mkyes \\
CUPID~\cite{agia2025cupid} & Curation & \mkno & \mkno & \mkpart & \mkpart & \mkno \\
DataMIL~\cite{dass2026datamil} & Curation & \mkno & \mkno & \mkpart & \mkpart & \mkno \\
Demo-SCORE~\cite{chen2025demoscore} & Curation & \mkno & \mkno & \mkno & \mkpart & \mkno \\
SCRIM~\cite{ciftci2026scrim} & Curation & \mkpart & \mkno & \mkno & \mkpart & \mkno \\
FAKTUAL~\cite{sirigiri2026faktual} & Curation & \mkno & \mkno & \mkno & \mkpart & \mkyes \\
Geom.\ entropy~\cite{luo2026geomentropy} & Curation & \mkno & \mkno & \mkno & \mkno & \mkyes \\
GUILD~\cite{dass2026guild} & Collection & \mkno & \mkno & \mkpart & \mkyes & \mkno \\
Mulligan~\cite{ankile2026mulligan} & Collection & \mkpart & \mkno & \mkno & \mkyes & \mkno \\
DISEIL~\cite{khanal2026diseil} & Collection & \mkyes & \mkno & \mkno & \mkyes & \mkno \\
FAIL-Detect~\cite{xu2025faildetect} & Monitoring & \mkpart & \mkno & \mkno & \mkno & \mkno \\
FIPER~\cite{romer2025fiper} & Monitoring & \mkpart & \mkno & \mkno & \mkno & \mkno \\
SID~\cite{ma2026sid} & Control & \mkno & \mkpart & \mkno & \mkno & \mkno \\
\midrule
\rowcolor{oursband}\textbf{DEMAND (ours)} & \textbf{Planning} & \mkpart & \mkyes & \mkyes & \mkyes & \mkyes \\
\bottomrule
\end{tabular}}
\par\vspace{2pt}
\begin{minipage}{\columnwidth}\scriptsize
\mkyes\ addressed, \mkpart\ partially, \mkno\ not, as reported in each paper. \emph{Bottleneck}: localizes the task segment that limits success. \emph{Phases}: distinguishes contact from free motion. \emph{Quantity}: predicts the data required for a target success. \emph{Allocation}: specifies which data to add or emphasize. \emph{Training-free}: applies before any policy is trained.
\end{minipage}
\end{table}

\noindent\textbf{Distribution shift and nearest-neighbor estimation.}\hspace{0.5em}
Imitation learning violates the i.i.d.\ assumption, because the states a policy visits depend on its own actions~\cite{ross2011dagger}. Execution error can thus grow exponentially with the horizon, even under stable dynamics and a smooth expert~\cite{simchowitz2025pitfalls}. Runtime monitors detect the resulting distribution shift with out-of-distribution scores calibrated on successful rollouts~\cite{xu2025faildetect,romer2025fiper}. Object-centric motion fields steer such states back toward the demonstrations~\cite{ma2026sid}. These methods operate at deployment. In nonparametric regression, the estimation error decreases with the local sample size at known rates~\cite{stone1982rates}, which motivates the coverage score that DEMAND relates, segment by segment, to success before training.

\section{Method}
\label{sec:method}

\begin{figure}[t]
\centering
\includegraphics[width=\columnwidth]{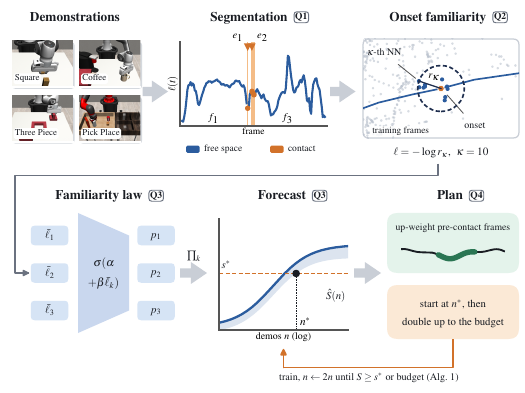}\par\vspace{-0.8em}
\caption{\textbf{Overview of DEMAND.} First, DEMAND segments each demonstration at contact events $e_k$ into free-space segments $f_k$ and measures the familiarity $\ell$ of each contact onset by the distance to its $\kappa$-th nearest training frame, shown on real data from a held-out Square demonstration. The familiarity law then maps the onset familiarity $\bar\ell_k$ to the success $p_k$ of the preceding free-space segment, and their product forecasts task success $\hat S(n)$. Finally, the forecast sets the plan: the data the target requires ($n^\ast$), from which training doubles up to the budget, and the pre-contact frames to emphasize. Tags mark the question of Sec.~\ref{sec:exp} that each step answers.}
\label{fig:method}
\end{figure}

\noindent\textbf{Motivation.}\hspace{0.5em}DEMAND builds on a conjecture motivated by two established findings. Contact transitions change how state errors propagate, and persistent contact constraints can attenuate deviations along the constrained directions~\cite{kong2024saltation}. Between contacts, a learned policy corrects deviations only through its own actions, its regression error decreases with the local sample size~\cite{stone1982rates}, and deviations compound outside the support of the data~\cite{ross2011dagger,simchowitz2025pitfalls}. We therefore hypothesize that the coverage of demonstrations near contact onsets, where free-space segments end, and not their number, predicts whether these segments are traversed. The four steps of DEMAND follow from it (Fig.~\ref{fig:method}, Alg.~\ref{alg:demand}): segmentation (Sec.~\ref{sec:seg}), onset coverage (Sec.~\ref{sec:fam}), a law from coverage to success (Sec.~\ref{sec:law}) and its inversion into a data plan (Sec.~\ref{sec:plan}), with the notation in Table~\ref{tab:notation}.

\subsection{Contact events and free-space segments}
\label{sec:seg}
Since most failed rollouts terminate between contacts, DEMAND first divides each task at its contacts. A learner maps inputs $z=\phi(o)$ to actions, where $\phi$ denotes its input representation, such as the task state or the features of an image encoder. A \emph{contact event} is a change in the contact or support relation among the gripper, the objects and the scene, such as a grasp, an insertion or a placement. In simulation, events are detected from contacts closer than 1\,mm, and single-frame changes are discarded. The most frequent event sequence across the demonstrations defines the task template $e_1,\dots,e_K$. When a benchmark specifies a success criterion, it replaces the final event. \emph{Free-space segment} $k$ spans from the completion of $e_{k-1}$ to the \emph{onset} of $e_k$, its first contact frame. A policy that reaches every onset has crossed every free-space segment, so the remaining steps examine the onsets.

The same segmentation classifies failed rollouts into three categories. Category~(i) denotes failure at a contact that was entered but not completed. Category~(ii) denotes failure before the next contact, for example, after an object is dropped. Category~(iii) denotes a timeout within a free-space segment while the policy is still active. Categories (ii) and (iii) constitute failures between contacts, and category~(i) later serves as a diagnostic of contact execution (Sec.~\ref{sec:plan}). All rules were set using successful episodes only.

\subsection{Familiarity}
\label{sec:fam}
With the onsets fixed, familiarity measures how densely the training data cover each of them. Inputs are the low-dimensional task state, standardized with statistics fixed across data sizes, and distances are Euclidean. Let $r_\kappa(z)$ denote the distance from $z$ to its $\kappa$-th nearest training frame, with $\kappa=10$ fixed in advance for all experiments, small enough to stay local to each onset and large enough to stay stable at the smallest data size. The familiarity of $z$ is $\ell(z) = -\log r_\kappa(z)$. For $d$-dimensional inputs and $M$ training frames, the nearest-neighbor density estimate is $\hat f(z) \propto \kappa / \big(M\, r_\kappa(z)^{d}\big)$, so that $\ell(z) = \tfrac{1}{d}\log\big(M \hat f(z)\big) + \mathrm{const}$, a logarithmic measure of the local amount of data. The number of frames $M$ grows in proportion to $n$, within 0.5\% in our data. Temporal correlation between frames and high input dimension weaken this density interpretation, so DEMAND treats $\ell$ as a geometric coverage score whose predictive validity is tested empirically (Sec.~\ref{sec:q3}). For segment $k$, $\bar\ell_k$ denotes the mean familiarity over the onset frames of $e_k$ in held-out reference demonstrations, a proxy for the states a policy must reach to traverse the segment. The forecast thus uses only the demonstrations, not the learner.

\begin{table}[t]
\centering\footnotesize
\setlength{\tabcolsep}{5pt}
\renewcommand{\arraystretch}{1.08}
\caption{Notation}
\vspace{-0.7em}
\label{tab:notation}
\begin{tabularx}{\columnwidth}{@{}>{$}l<{$} X@{}}
\toprule
e_1,\dots,e_K & contact events of the task template \\
z=\phi(o) & learner input representation of observation $o$ \\
\ell(z),\ \bar\ell_k & familiarity $-\log r_\kappa(z)$, with $r_\kappa$ the $\kappa$-th neighbor distance, and its mean over reference onsets of $e_k$ \\
n,\ M & number of demonstrations, of training frames \\
p_k,\ a_k & probability of reaching the onset of $e_k$, of completing $e_k$, each given the preceding steps \\
\alpha,\ \beta & parameters of the familiarity law \\
\hat S(n) & forecast success \\
s^\ast,\ n^\ast & target success, least candidate size forecast to attain it \\
C & contact-execution diagnostic \\
\bottomrule
\end{tabularx}
\end{table}

Familiarity thus measures coverage, and the next step relates coverage to success.

\subsection{The familiarity law}
\label{sec:law}
The segmentation of Sec.~\ref{sec:seg} factorizes success. Let $p_k$ denote the probability of reaching the onset of $e_k$ given that all earlier events were completed, and $a_k$ the probability of completing $e_k$ given that its onset was reached. For tasks whose success is the completion of the template, the chain rule gives $S = \prod_{k} p_k a_k$ exactly, without any independence assumption. Following the hypothesis above, each traversal term is modeled empirically as
\begin{equation}
p_k \approx \sigma\big(\alpha + \beta\, \bar\ell_k\big),
\label{eq:law}
\end{equation}
where $\sigma$ is the logistic function. With the fitted $\beta>0$, Eq.~\eqref{eq:law} increases with the local amount of data and then saturates, a form motivated by, not derived from, scaling laws. The parameters $\alpha$ and $\beta$ are fitted on the law-fitting families and are shared across segments and tasks. The forecast sets $a_k=1$. This is a modeling approximation, motivated by the minority of failures at contacts (Sec.~\ref{sec:q1}), not a consequence of the chain rule. The resulting forecast for $n$ demonstrations is
\begin{equation}
\hat S(n) = \textstyle\prod_{k=1}^{K} \sigma\big(\alpha + \beta\, \bar\ell_k(n)\big),
\label{eq:forecast}
\end{equation}
where $\bar\ell_k(n)$ is computed against a training set of size $n$. Eq.~\eqref{eq:forecast} requires no trained policy. It takes 19\,s on a CPU, against 1 to 6\,h for one training round.

\begin{algorithm}[t]
\caption{DEMAND data planning}
\label{alg:demand}
\footnotesize
\begin{algorithmic}[1]
\Require pool $\mathcal D$, references $\mathcal R$, target $s^\ast$, sizes $\mathcal N$, budget $n_{\max}$, $\alpha,\beta$
\State segment $\mathcal D$ and $\mathcal R$ at contact events $e_{1:K}$ \Comment{Sec.~\ref{sec:seg}}
\State \textbf{for} $n\in\mathcal N$: $\hat S(n)\gets\prod_k\sigma\big(\alpha+\beta\,\bar\ell_k(n)\big)$ \Comment{Eqs.~\eqref{eq:law}, \eqref{eq:forecast}}
\State \textbf{if} $n^\ast(s^\ast)$ is undefined \textbf{return} ``no forecast'' \Comment{Eq.~\eqref{eq:nstar}}
\State $n\gets\min\big(n^\ast(s^\ast),\,n_{\max}\big)$
\Loop
  \State train on $n$ demonstrations, evaluate $S$ and $C$
  \State \textbf{if} $S\ge s^\ast$ \textbf{return} the policy, \textbf{elif} $n=n_{\max}$ \textbf{return} $C$
  \State $n\gets\min(2n,\,n_{\max})$
\EndLoop
\end{algorithmic}
\end{algorithm}

\subsection{From the law to a data collection plan}
\label{sec:plan}
Inverting the forecast addresses the four questions of Sec.~\ref{sec:intro}.

\noindent\textbf{How data relates to capability.}\hspace{0.5em}
$\hat S(n)$ ranks tasks and datasets by the success expected with $n$ demonstrations, before any policy is trained.

\noindent\textbf{Where data is missing.}\hspace{0.5em}
The segmentation separates the frames that precede contacts from those at contacts, so the plan can emphasize them during training. Whether these frames carry the missing data is tested in Q2.

\noindent\textbf{How much data a target needs.}\hspace{0.5em}
The least candidate size forecast to attain a target success $s^\ast$ is
\begin{equation}
n^\ast(s^\ast) = \min \big\{ n \in \mathcal N : \hat S(n) \ge s^\ast \big\}.
\label{eq:nstar}
\end{equation}
If no size qualifies, the target is not forecast within the pool, which does not make it unattainable. The familiarity $\bar\ell_k(n)$ is computed on subsets of an existing pool, and forecasting beyond it requires a model of coverage growth, tested only in an exploratory way (Sec.~\ref{sec:q3}). After training, $C = 1 - f_{\mathrm{(i)}}$, with $f_{\mathrm{(i)}}$ the fraction of rollouts that fail at a contact, indicates whether more data alone may fall short. It depends on the policy and is not a guaranteed ceiling.

\noindent\textbf{How to fill the gap.}\hspace{0.5em}
Training starts at $n^\ast$ and doubles the data while success stays below $s^\ast$, up to the budget, so a forecast error costs training rounds rather than the target (Alg.~\ref{alg:demand}). Up-weighting the frames that precede contacts is a complementary step, evaluated separately at a fixed data size (Sec.~\ref{sec:q4}).

\section{Experiments}
\label{sec:exp}
The four questions of Sec.~\ref{sec:intro} test the four steps of DEMAND in turn. \textbf{Q1.} Do failed rollouts terminate mainly between contacts as data grow (Sec.~\ref{sec:q1})? \textbf{Q2.} Do the frames of free-space segments carry more of the capability than those at contacts (Sec.~\ref{sec:q2})? \textbf{Q3.} Does familiarity forecast capability before training better than data size (Sec.~\ref{sec:q3})? \textbf{Q4.} Does the plan reach a target at a lower cost than common collection strategies (Sec.~\ref{sec:q4})?

\subsection{Experimental setup}
\label{sec:setup}
\begin{table}[t]
\centering\footnotesize
\setlength{\tabcolsep}{2.6pt}
\renewcommand{\arraystretch}{1.05}
\caption{Experimental setup}
\vspace{-0.7em}
\label{tab:setup}
\resizebox{\columnwidth}{!}{%
\begin{tabular}{@{}llcccc l@{}}
\toprule
\textbf{Study} & \textbf{Learner} & \textbf{Tasks} & \textbf{Demos} & \textbf{Policies} & \textbf{Rollouts} & \textbf{Answers} \\
\midrule
\rowcolor{grpAbg}\multicolumn{7}{@{}l}{\color{grpAfg}\textbf{Imitation learners, published training recipe}} \\
Law fitting & BC-RNN~\cite{mandlekar2022robomimic} & 5 & 25--800 & 90 & 45{,}000 & Q1, Q3 \\
New families & BC-RNN~\cite{mandlekar2022robomimic} & 5 & 25--800 & 90 & 45{,}000 & Q1, Q3 \\
Frame ablation & BC-RNN~\cite{mandlekar2022robomimic} & 5 & 200 & 90 & 45{,}000 & Q2, Q4 \\
Large datasets & BC-RNN~\cite{mandlekar2022robomimic} & 5 & 200--3200 & 55 & 27{,}500 & Q3 \\
Other learners & Diffusion Policy~\cite{chi2023diffusion} & 5 & 25--800 & 31 & 15{,}500 & Q1 \\
 & BC-RNN (image)~\cite{mandlekar2022robomimic} & 5 & 100--800 & 15 & 3{,}000 & Q1 \\
Perturbations & BC-RNN~\cite{mandlekar2022robomimic} & 5 & 100--800 & 20$^\ast$ & 16{,}000 & Q1, Q3 \\
End-to-end case & BC-RNN~\cite{mandlekar2022robomimic} & 1 & 25--800 & 24 & 12{,}000 & Q4 \\
\rowcolor{grpBbg}\multicolumn{7}{@{}l}{\color{grpBfg}\textbf{Imitation learners, shortened training recipe}} \\
Development grids & BC-RNN~\cite{mandlekar2022robomimic} & 10 & 25--3200 & 360 & 180{,}000 & Q3, Q4 \\
\rowcolor{grpCbg}\multicolumn{7}{@{}l}{\color{grpCfg}\textbf{Vision-language-action models, published fine-tuning recipes}} \\
LIBERO-10 & OpenVLA~\cite{kim2024openvla} & 10 & 10--50 & 3 & 1{,}500 & Q1, Q3 \\
 & OpenVLA-OFT~\cite{kim2025oft} & 10 & 10--50 & 3 & 1{,}500 & Q1, Q3 \\
 & $\pi_0$~\cite{black2024pi0} & 10 & 10--50 & 3 & 1{,}500 & Q1, Q3 \\
 & $\pi_0$-FAST~\cite{pertsch2025fast} & 10 & 10--50 & 3 & 1{,}500 & Q1, Q3 \\
 & GR00T N1.6~\cite{nvidia2025gr00t} & 10 & 10--50 & 3 & 1{,}500 & Q1, Q3 \\
Spatial, Object, Goal & $\pi_0$~\cite{black2024pi0} & 30 & 10, 50 & 6 & 3{,}000 & Q1 \\
 & $\pi_0$-FAST~\cite{pertsch2025fast} & 30 & 10, 50 & 6 & 3{,}000 & Q1 \\
 & GR00T N1.6~\cite{nvidia2025gr00t} & 10 & 10, 50 & 2 & 1{,}000 & Q1 \\
\bottomrule
\end{tabular}}
\par\vspace{2pt}
\begin{minipage}{\columnwidth}\scriptsize
\emph{Demos}: demonstrations per policy, per task for LIBERO. Families are robomimic and MimicGen tasks with a Panda arm, except nut assembly and pick-and-place (Sawyer). $^\ast$Re-evaluated under 4 perturbations, not retrained.
\end{minipage}
\end{table}

\noindent\textbf{Tasks and learners.}\hspace{0.5em}
The studies are summarized in Table~\ref{tab:setup}. The task families are taken from robomimic and MimicGen~\cite{mandlekar2022robomimic,mandlekar2023mimicgen}. Training sets of 25 to 800 demonstrations are drawn as nested subsets of a pool of 800, and 200 further demonstrations are held out for familiarity. Imitation learners are trained with their published recipes and equal steps at every data size and are evaluated at the final checkpoint. The vision-language-action models are fine-tuned on LIBERO~\cite{liu2023libero}.

\noindent\textbf{Baselines.}\hspace{0.5em}
Forecasts are compared with data size and with the number of contact events together with data size. The collection strategies of Table~\ref{tab:cost} cover the 3 common ways of setting the amount of data: iteration, extrapolation and a fixed budget. Doubling from 25 demonstrations, the smallest data size, repeats collection, training and evaluation until the target is met. Pilot extrapolation fits success on pilots of 25, 50 and 100 demonstrations and extrapolates it to the target, as in data scaling studies~\cite{lin2025scaling,zha2025fsc}. A fixed budget of 800 demonstrations, the largest data size, is collected in a single round, as in standard benchmark datasets~\cite{mandlekar2022robomimic}. Frame weighting is compared with uniform weighting and contact up-weighting, since contacts are widely regarded as hardest.

\noindent\textbf{Protocol.}\hspace{0.5em}
Each policy is evaluated with 500 rollouts (200 for the image-based learner and each perturbation), which bounds the standard error of a success rate by 2.3 points (3.5 for 200). The law parameters are fitted only on the law-fitting families, and every forecast is scored on other families or conditions. Analyses added afterwards are reported as exploratory. Main results use 3 seeds and 95\% bootstrap intervals.

\begin{figure}[t]
\centering
\includegraphics[width=\columnwidth]{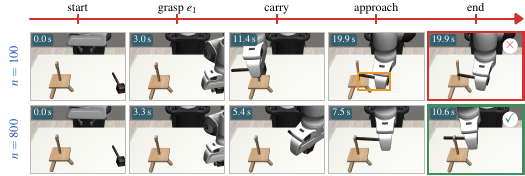}\par\vspace{-0.8em}
\caption{\textbf{A policy stalls between contacts, not at a contact.} BC-RNN on Threading D0 from the same initial state. With 100 demonstrations (top), the policy grasps the needle but stalls before the threading contact (orange box) and times out. With 800 (bottom), it threads the needle in 10.6\,s.}
\label{fig:filmstrip}
\end{figure}

\begin{figure}[t]
\centering
\includegraphics[width=\columnwidth]{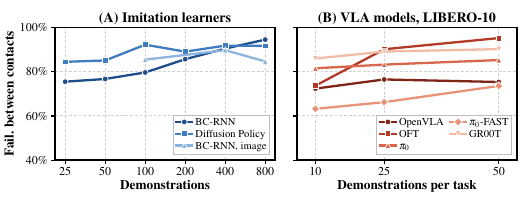}\par\vspace{-0.8em}
\caption{\textbf{Most failed rollouts end between contacts.} Fraction of failed rollouts that end between contacts, for imitation learners with the published recipe (A) and for VLA models on LIBERO-10 (B).}
\label{fig:results}
\end{figure}

\begin{figure}[t]
\centering
\includegraphics[width=\columnwidth]{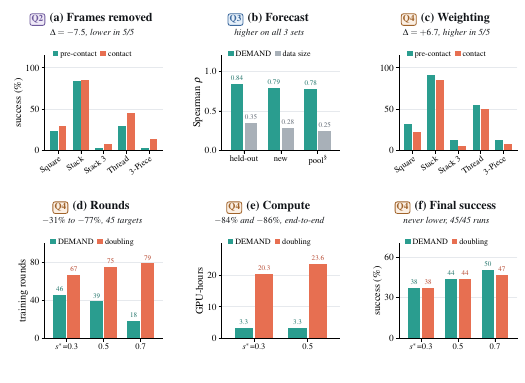}\par\vspace{-0.8em}
\caption{\textbf{DEMAND locates the missing data, forecasts capability and fills the gap at a lower cost.} BC-RNN, 3 seeds. (a,\,c)~Success at 200 demonstrations after removing (a) or up-weighting (c) the pre-contact or the contact frames, with the paired difference ($95\%$ bootstrap intervals $[-12.2,-3.3]$ and $[3.1,9.9]$). (b)~Rank correlation of forecasts made before training with the observed success. $^\S$Exploratory. (d--f)~Starting at $n^\ast$ against doubling, replayed on the trained grids: training rounds per target (d) and final success (f), shortened recipe, and GPU-hours in the end-to-end case (e).}
\label{fig:evidence}
\end{figure}

\begin{table}[t]
\centering\footnotesize
\setlength{\tabcolsep}{4.5pt}\setlength{\aboverulesep}{0pt}\setlength{\belowrulesep}{0pt}
\renewcommand{\arraystretch}{1.15}
\caption{Collection cost over 45 targets per recipe}
\vspace{-0.7em}
\label{tab:cost}
\resizebox{\columnwidth}{!}{%
\begin{tabular}{@{}l||ccc|ccc@{}}
\toprule
 & \multicolumn{3}{c|}{\textbf{Published recipe}} & \multicolumn{3}{c}{\textbf{Shortened recipe}} \\
\textbf{Strategy} & \textbf{Reached}\,$\uparrow$ & \textbf{Rounds}\,$\downarrow$ & \textbf{Demos}\,$\downarrow$ & \textbf{Reached}\,$\uparrow$ & \textbf{Rounds}\,$\downarrow$ & \textbf{Demos}\,$\downarrow$ \\
\midrule
Doubling from 25 & \textbf{18} & 224 & 26.1k & \textbf{22} & 221 & \underline{25.8k} \\
Pilot extrapolation & 17 & 175 & \textbf{16.7k} & 18 & 159 & \textbf{13.0k} \\
Fixed 800 & \textbf{18} & \textbf{45} & 36.0k & 21 & \textbf{45} & 36.0k \\
\rowcolor{oursband}\textbf{Start at $n^\ast$ (DEMAND)} & \textbf{18} & \underline{103} & \underline{24.1k} & \textbf{22} & \underline{103} & 26.2k \\
\bottomrule
\end{tabular}}
\par\vspace{2pt}
\begin{minipage}{\columnwidth}\scriptsize
5 families, $s^\ast\in\{0.3,0.5,0.7\}$, 3 seeds. \emph{Reached}: targets met within 800 demonstrations, out of 18 and 22 reachable. Best in bold, second best underlined.\end{minipage}
\end{table}

\subsection{Where policies fail}
\label{sec:q1}
To answer Q1, we classify every failed rollout by the segment and the category in which it terminates (Sec.~\ref{sec:seg}). As shown in Figs.~\ref{fig:filmstrip} and~\ref{fig:results}, 74--95\% of failed rollouts terminate between contacts at the largest data size for the 3 imitation learners and the 5 models on LIBERO-10. For BC-RNN, this fraction rises from 75\% at 25 demonstrations to 95\% at 800, and it rises from 10 to 50 demonstrations per task for all 5 vision-language-action models on LIBERO-10 and 6 of 7 further model--suite pairs. Under action noise, observation noise, latency and object pose shifts, 83--88\% of failures still end between contacts. Because free-space segments last longer and contain the timeouts, we also count timeouts separately (exploratory): 83\% of BC-RNN failures at 800 demonstrations still end between contacts, and a rollout that enters a free-space segment fails there 4.6 times as often as one that enters a contact (3.7\% against 0.8\%). On real-robot data with human interventions~\cite{liu2023sirius} (exploratory, contacts inferred from motion), 79\% of first interventions begin outside contact, and contact is rarer at their onset than in the preceding policy frames (20.9\% against 25.7\%). Location alone still does not show where data is missing, and Q2 tests this directly.

\subsection{Where data is missing}
\label{sec:q2}
To answer Q2, we remove the frames of one phase from 200 training demonstrations and retrain, masking the same number of frames in every removal. Pre-contact frames are the 20 frames before each onset, about 1\,s at the 20\,Hz control rate. Removing them lowers success by 7.5 percentage points more than removing the contact frames, in all 5 families (Fig.~\ref{fig:evidence}a). Removing the other free-space frames lowers success about as much, so the free-space segments as a whole carry the capability. The missing data thus lies between contacts, and Q3 asks how much of it a target requires.

\subsection{Forecasting data requirements}
\label{sec:q3}
To answer Q3, we rank the observed success by forecasts made before training (Fig.~\ref{fig:evidence}b). Familiarity reaches 0.84 on held-out and 0.79 on new families, against 0.35 and 0.28 for data size and 0.78 and 0.53 for the number of contact events with data size. Within a task, familiarity rises with data size, so its advantage lies across tasks, where equal data covers the onsets to different degrees. Under the 4 perturbations, familiarity reaches 0.85 to 0.88, against 0.53 to 0.57 for data size, and a pool of 100 demonstrations already ranks datasets of up to 800 (exploratory). As a diagnostic, $C$ was not exceeded at 1600 and 3200 demonstrations in any of 10 shortened-recipe tests, 8 of which could have exceeded it. For the absolute level, refitting $\alpha$ on 1 trained pilot policy matches $n^\ast$ for all 3 targets reached within 800 demonstrations and places it beyond 800 for 8 of the 9 other targets, against 3 and 3 for pilot extrapolation with 9 policies. For vision-language-action models, one pilot per task with a shared slope in $\log n$ forecasts success at 50 demonstrations with a mean absolute error of 10.6 points.

\subsection{Filling the gap}
\label{sec:q4}
To answer Q4, we first reweight the existing frames. With 200 demonstrations, up-weighting the pre-contact frames yields 6.7 percentage points more success than up-weighting the contacts, in all 5 families (Fig.~\ref{fig:evidence}c), and raises success over uniform weighting in 3 of 5 families at the same training budget. Table~\ref{tab:cost} replays the 4 collection strategies on the trained grids with uniform weighting, excluding the 200 reference demonstrations. Starting at $n^\ast$ reaches the same targets as doubling with 54\% and 53\% fewer training rounds under the published and shortened recipes, fewer in every family and target (Fig.~\ref{fig:evidence}d), and with the published recipe also fewer demonstrations (24.1k against 26.1k). Its final policy is never less successful (Fig.~\ref{fig:evidence}f), in all 45 shortened-recipe and all 42 trained published-recipe combinations. The forecast amount is an early start rather than an exact budget, consistent with the absolute level in Sec.~\ref{sec:q3}: with the published recipe it reaches 4 of 18 reachable targets in the first round, falls short of the others by a median of 18 points, mostly 2 doublings below the smallest sufficient amount, and ends at that amount for 15 of 18. The fixed budget needs 37 to 50\% more demonstrations, so it is cheaper than DEMAND only if a training round costs more than 206 demonstrations (169 with the shortened recipe). End to end on Threading D1, DEMAND needed 1 round and 3.3 GPU-hours against 5 to 6 rounds and 20 to 24 GPU-hours for doubling (Fig.~\ref{fig:evidence}e).

\section{Conclusion}
\label{sec:conclusion}
In this work, we propose DEMAND, a procedure that plans data for robot imitation learning before training. We show that most failed rollouts of imitation policies terminate in the free-space segments between contacts, and we turn the familiarity of contact onsets into a forecast of the data a target requires. Across 784 policies of 8 learners in simulation, we find that DEMAND ranks capability before training better than data size and, used as a starting budget on existing BC-RNN training grids, reaches the same targets as doubling the dataset with 53 to 54\% fewer training rounds, without lowering final success. Apart from an exploratory real-robot check, the results are limited to simulation and to candidate pools with reference demonstrations. Separating where failures appear from where they originate, calibrating absolute forecasts and testing onset-guided collection on real robots remain open.

%% Use plainnat to work nicely with natbib. 

{\footnotesize
\setlength{\bibsep}{1.2pt plus 0.3pt}
\bibliographystyle{plainnat}
\bibliography{refs}
}

\end{document}